\pdfoutput=1
\documentclass[letterpaper]{article} % DO NOT CHANGE THIS
\usepackage{aaai2027}  % DO NOT CHANGE THIS
\usepackage[hyphens]{url}  % DO NOT CHANGE THIS
\usepackage{graphicx} % DO NOT CHANGE THIS
\usepackage{natbib}  % DO NOT CHANGE THIS AND DO NOT ADD ANY OPTIONS TO IT
\usepackage{caption} % DO NOT CHANGE THIS AND DO NOT ADD ANY OPTIONS TO IT
\usepackage{multirow}  % For merged cells
\usepackage{adjustbox}
\usepackage{amssymb}
\usepackage{amsfonts}
\usepackage{xspace}
\usepackage{amsmath}
\usepackage{bm}
\usepackage{pifont}
\usepackage{overpic}
\usepackage{wasysym}  % For circle symbols
\usepackage{threeparttable}  % For table notes
\usepackage[table]{xcolor}  % for colors and \rowcolor

\usepackage{algorithm}
\usepackage{algorithmic}

\usepackage{newfloat}
\usepackage{listings}
\DeclareCaptionStyle{ruled}{labelfont=normalfont,labelsep=colon,strut=off} % DO NOT CHANGE THIS
\floatstyle{ruled}
\newfloat{listing}{tb}{lst}{}
\floatname{listing}{Listing}

\usepackage{booktabs}

\newcommand{\ie}{\textit{i}.\textit{e}.}

\newcommand{\thickhline}{\noalign{\hrule height 1pt}}

\newcolumntype{M}[1]{%
	>{\centering\arraybackslash}m{#1}%
}

\definecolor{successgreen}{RGB}{20,140,120}   % success
\definecolor{dangerred}{RGB}{200,55,65} 
\definecolor{mygray}{gray}{.9} 
\definecolor{mygreen}{RGB}{93,174,86}

\title{Multimodal Ophthalmic Diagnosis from Unimodal Foundation Priors \\ with Limited Paired Data}
\author{
    Xinrong Zeng\textsuperscript{\rm 1}\equalcontrib,
    Jianan Wei\textsuperscript{\rm 1}\equalcontrib,
    Jiaxing Shi\textsuperscript{\rm 2},
    Xujie Zheng\textsuperscript{\rm 1},\\
    Xiaohui Song\textsuperscript{\rm 1},
    Yujia Wang\textsuperscript{\rm 2},
    Wenguan Wang\textsuperscript{\rm 1}\corresponding
}
\affiliations{
    \textsuperscript{\rm 1}Zhejiang University, 
    \textsuperscript{\rm 2}Zhejiang Sci-Tech University\\
    \{zengxinrong.gm, weijianan.gm, shijiaxing017, jasminezzz1011, songxiaohui1991, \\ yujia1673, wenguanwang.ai\}@gmail.com
}

\begin{document}

\maketitle
\begin{abstract}
Multimodal ophthalmic diagnosis depends on complementary evidence, yet paired multimodal data are limited and available examinations vary across patients. 
Modality-specific ophthalmic foundation models provide strong priors, but directly fusing their heterogeneous representations can obscure modality-specific cues and amplify modality dominance.
To address these gaps, we propose \textsc{Focus}, a \underline{\textbf{F}}ramework for \underline{\textbf{O}}phthalmic \underline{\textbf{C}}ross-modal \underline{\textbf{U}}nification with \underline{\textbf{S}}upervision under limited paired data.
First, \textsc{Focus} performs \textit{Evidence Decomposition} to decompose foundation priors into modality-shared \textit{General Evidence} and modality-specific \textit{Specialized Evidence}, which are regularized by alignment and orthogonality constraints, promoting cross-modal semantic consistency and reducing redundancy.
Second, we train a lightweight task-specific multimodal branch and use its output as a \textit{Synergy Anchor}, against which the fused representation of the decomposed evidence is aligned to explicitly guide collaborative diagnosis.
Third, we employ \textit{Tripartite Diagnostic Logit Routing} to route and aggregate the diagnostic logits derived from \textit{General Evidence}, \textit{Specialized Evidence}, and \textit{Synergy Anchor}.
Evaluation on an in-house cohort and two public benchmark suites shows that \textsc{Focus} outperforms supervised multimodal networks and foundation-feature fusion baselines. Ablations and further analyses validate the contributions of its components and robustness under reduced paired supervision and diverse modality compositions.
\end{abstract}

\begin{links}
    \link{Code}{https://github.com/zengxinrong/FOCUS}
\end{links}

\section{Introduction}
Ophthalmic diseases are among the leading causes of irreversible vision loss worldwide and pose a substantial burden on public health systems~\cite{steinmetz2021causes}.
In clinical ophthalmology, reliable assessment often requires complementary evidence from imaging modalities and clinical records, where structural, functional, and contextual information are jointly interpreted to support diagnostic decisions~\cite{lee2021recommendations}.
Nevertheless, most ophthalmic AI systems~\cite{nguyen2025deep,de2018clinically} remain predominantly constrained to a single modality.
While recent efforts~\cite{miccai19-mmcamd, jbhi22-mmcamd,wu2023gamma} have attempted to exploit multimodal information, they generally assume modality-complete inputs.
Such rigid assumptions prevent these methods from leveraging the full potential of multimodal learning, inevitably capping their diagnostic upper bound and restricting their applicability across complex, heterogeneous patient cohorts~\cite{luo2024harvardgf}.

\begin{figure}[!tb]
	\centering
	\includegraphics[width=\linewidth]{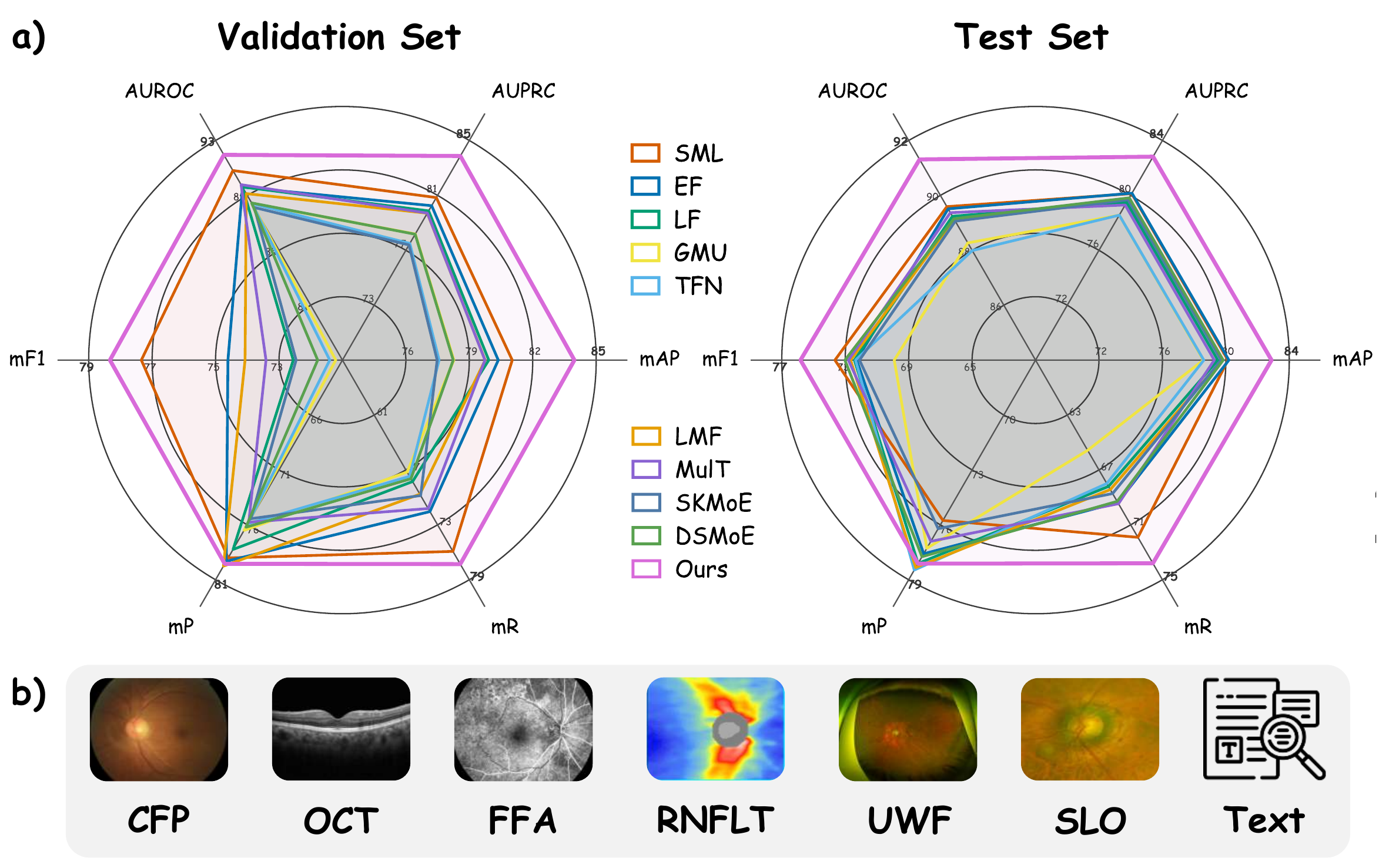}
	\caption{a) Evaluation results on the in-house benchmark. b) Diverse ophthalmic modalities utilized in our framework.}
	\label{fig:motivation}
\end{figure}

This limitation stems from the scarcity of paired multimodal data.
Collecting complete multimodal ophthalmic cohorts is cost-prohibitive, as clinical examinations vary across patients, and modality availability is inherently asymmetric across diseases, hospitals, and longitudinal visits~\cite{raja2020octfundus,luo2024harvardgf}.
Consequently, while training a unified multimodal network from scratch naturally captures cross-modal synergy~\cite{girdhar2022omnivore,zhou2025unialign, yin2024fusion}, the limited data bottleneck restricts its representation capacity and makes the model highly prone to overfitting~\cite{wang2020makes, qu2026omnigaze,wei2026generalizable}.
Meanwhile, abundant unlabeled data have driven a boom in ophthalmic foundation models~\cite{zhou2023foundation,qiu2024development,shi2024rnflt2vec,shi2025multimodal,li2025visionunite,silva2025foundation}.
Large-scale modality-specific pre-training endows these models with robust feature extraction capabilities, but inherently leaves their representations fragmented across heterogeneous spaces.
This creates a critical dilemma: specialty-specific foundation models remain largely confined to single imaging modalities, while unified multimodal models, despite their cross-modal synergy, struggle with domain-specific data scarcity and the integration of heterogeneous modalities for comprehensive clinical analysis.
Faced with this impasse, a question naturally arises: \textit{Can we turn powerful yet fragmented foundation representations into coherent multimodal diagnostic evidence?}

This problem can be essentially formulated into two distinct sub-problems:
{\ding{182}}  \textit{how can we unify the representations of heterogeneous modalities extracted from uni-modal foundation models?} 
This challenge stems from \textbf{Cross-Modality Heterogeneity}:
Ophthalmic diagnostics span fundamentally different dimensions and formats, ranging from 1D clinical texts and 2D fundus photographs to 3D OCT volumes.
Most existing fusion approaches assume that different modalities contain a fixed information distribution across different samples~\cite{zhang2023provable,zhang2026multimodal}. In reality, when applied to multimodal learning, directly fusing such misaligned features often triggers ``Modality Competition''~\cite{wang2020makes,peng2022balanced}, where a dominant modality monopolizes the joint latent space and suppresses distinct domain-specific features. This can result in severely compromised predictions when crucial disease information is only present in an underrepresented modality;
{\ding{183}} \textit{how can different combinations of available modalities be effectively coordinated for diagnosis?} 
This necessitates \textbf{Dynamic Modality Composition}:
Different modality combinations provide complementary, diagnostically significant information. For example, in ophthalmology, modality combinations vary by condition and severity: early retinal screening often relies solely on CFP~\cite{gulshan2016development}, whereas glaucoma or severe conditions necessitate extra examinations like OCT, FFA, or VF~\cite{wang2022artificial}. 
Thus, multimodal diagnosis requires a flexible reasoning mechanism that can accommodate dynamically available examinations and exploit their complementary diagnostic value.

To address these challenges, 
we propose \textsc{Focus}: a \underline{\textbf{F}}ramework for \underline{\textbf{O}}phthalmic \underline{\textbf{C}}ross-modal \underline{\textbf{U}}nification with \underline{\textbf{S}}upervision under limited paired data.
\textsc{Focus} consists of three key components.
\textbf{First}, 
to unify heterogeneous foundation representations ({\ding{182}}) while mitigating modality competition, \textit{General--Specialized Evidence Decomposition} decomposes foundation priors across available modalities into \textit{General Evidence} and \textit{Specialized Evidence}. This decomposition is regularized by two constraints: a CMD-based alignment loss that promotes cross-modal semantic consistency in General Evidence, and a soft orthogonality loss that reduces redundancy between General and Specialized Evidence, thereby encouraging the two to retain modality-shared and modality-specific information for subsequent sample-dependent integration.
\textbf{Second},
building on this structured evidence, 
\textit{Semantic Grounding} further introduces task-specific cross-modal synergy into the heterogeneous foundation representations ({\ding{182}}).
Specifically, it trains a lightweight multimodal branch on the target task and uses its output as a \textit{Synergy Anchor}. 
The semantic grounding loss then aligns the fused foundation-derived evidence with its corresponding Synergy Anchor, serving as an explicit constraint to guide collaborative diagnosis.
\textbf{Third},
to coordinate these evidence sources under varying modality availability ({\ding{183}}),
\textit{Tripartite Diagnostic Logit Routing} adaptively combines them according to both modality availability and sample-specific evidence, enabling flexible coordination of general, specialized, and synergistic information across different modality compositions.

Extensive experiments on an in-house clinical cohort and seven public ophthalmic datasets demonstrate that \textsc{Focus} consistently outperforms supervised multimodal networks and fusion methods using the same foundation representations across glaucoma and retinal disease diagnosis.
Further analyses show that \textsc{Focus} remains robust as supervision decreases and handles diverse modality combinations, validating its ability to transform fragmented unimodal priors into coherent multimodal diagnostic evidence.

\section{Related Work}
\label{sec:related}
\noindent\textbf{Unimodal and Multimodal Retinal Diagnosis.} 
Advances in deep learning~\cite{wei2026generative, zhao2023enhancing} have reshaped automated retinal diagnosis~\cite{litjens2017survey}, and most early methods operate on a single imaging modality.
Models trained on color fundus photography (CFP) are now widely applied to the diagnosis of diabetic retinopathy~\cite{gulshan2016development}, age-related macular degeneration~\cite{burlina2017automated}, and glaucoma~\cite{liu2019development}.
OCT-based models segment retinal layers~\cite{pekala2019deep} and classify diseases directly from OCT scans~\cite{de2018clinically}.
Deep learning has also been applied to visual field testing~\cite{asaoka2016detecting} and OCT angiography~\cite{bowd2022deep}.

Nonetheless, unimodal methods observe retinal diseases from a single clinical perspective, whereas ophthalmic diagnosis often requires complementary evidence across multiple modalities.
Therefore, recent methods adopt multimodal inputs for a more comprehensive pathological view.
For instance, two-stream architectures jointly utilize CFP and OCT data for the diagnosis of macular degeneration~\cite{miccai19-mmcamd, jbhi22-mmcamd} and glaucoma~\cite{wu2023gamma}.
Subsequent efforts improve robustness under incomplete CFP/OCT pairs by introducing disentangled representation learning~\cite{qu2025learning} (IMDR~\cite{liu2025incomplete}, EDRL~\cite{wang2025robust}) and cross-modal transport (RIMA~\cite{yu2025robust}).
However, such models still rely on jointly trained, task-specific backbones and are confined to a fixed CFP/OCT pair.
In contrast, \textsc{Focus} decomposes frozen features of independently pretrained foundation models across more than two heterogeneous modalities, from 1D clinical text to 3D OCT volumes, and coordinates arbitrary modality subsets without completion under limited paired data.

\noindent\textbf{Ophthalmic Foundation Models.} The emergence of foundation models~\cite{fu2026foundation} has reoriented machine learning from task-specific training toward large-scale pretraining followed by lightweight adaptation across downstream tasks~\cite{bommasani2021opportunities, zhou2024image, han2024facing}. 
In medical AI~\cite{gao2026clinically, chen2026tractogram, chen2025deep, zhao2025mtms, xu2025echogpt}, the data-rich field of ophthalmology has witnessed the rapid development of specialized foundation models. RETFound~\cite{zhou2023foundation} establishes a milestone by leveraging 1.6 million unlabeled CFP and OCT images for large-scale pretraining to develop separate encoders for each modality.
By contrast, VisionFM~\cite{qiu2024development} trains a unified encoder using a larger corpus of 3.4 million images spanning eight distinct modalities. Narrowing the diagnostic focus, RNFLT2Vec~\cite{shi2024rnflt2vec} introduces an OCT-based foundation model specifically tailored for glaucoma diagnosis.
More recently, EyeCLIP~\cite{shi2025multimodal}, VisionUnite~\cite{li2025visionunite}, and FLAIR~\cite{silva2025foundation} further integrate clinical reports via image-text contrastive learning.

Although these models leverage diverse modalities during pretraining, their architectures lack explicit cross-modal reasoning, typically relying on either isolated encoders or a single modality-agnostic backbone.
While MIRAGE~\cite{morano2025multimodal} achieves cross-modal learning via paired OCT/SLO images, its strict reliance on fixed modality pairs limits its scalability to broader multimodal settings.

\section{Method}
\label{sec:method}

\subsection{Problem Formulation}
\label{sec:problem_setup}
We consider the problem of multimodal ophthalmic diagnosis under dynamic modality availability.
Let $\mathcal{D}=\{(\bm{x}_n,\bm{m}_n,\bm{y}_n)\}_{n=1}^{N}$ denote a dataset of $N$ \textit{i.i.d.} samples drawn from a joint distribution over an incomplete multimodal space. 
For the $n$-th patient, let $\bm{x}_n=(x_n^1,x_n^2,\dots,x_n^K)$ denote the modality-specific observations, $\bm{m}_n\in\{0,1\}^{K}$ be the modality-availability mask, and $\bm{y}_n\in\{0,1\}^{C}$ be the diagnostic label. 
Here, $m_n^k\!=\!1$ indicates the presence of modality $k$ for patient $n$ ($0$ otherwise), yielding the set of available modalities as $\mathcal{M}_n=\{k\mid m_n^k=1\}$.

\subsection{Method Overview}
\label{sec:overview}
\begin{figure*}[t]
	\centering
	\hspace*{-3mm}
	\includegraphics[width=1.01\linewidth]{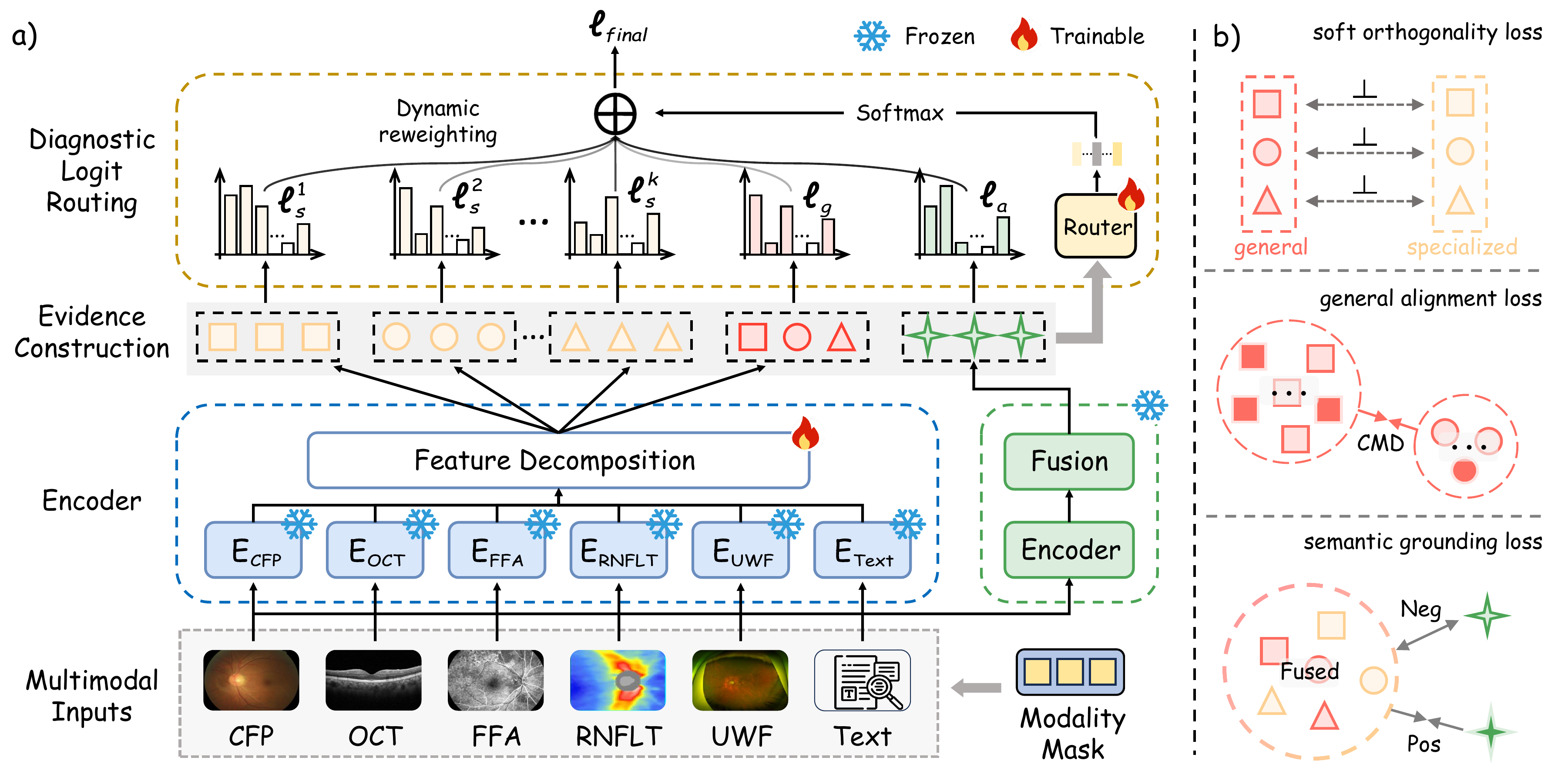}
	\put(-30,230){\fontsize{8pt}{10pt}\selectfont (Eq.~\ref{eq:orth_loss})}
	\put(-30,143){\fontsize{8pt}{10pt}\selectfont (Eq.~\ref{eq:align_loss})}
	\put(-33.5,63){\fontsize{8pt}{10pt}\selectfont (Eq.~\ref{eq:ground_loss})}
	\caption{Overview of \textsc{Focus}. 
		(\raisebox{-0.8ex}{\includegraphics[height=1.25em]{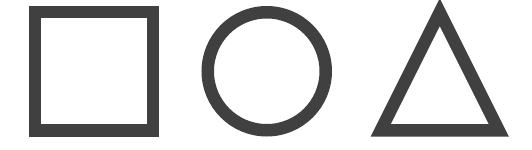}})
		denote different input modalities, while
		( \raisebox{-0.3ex}{\includegraphics[height=0.9em]{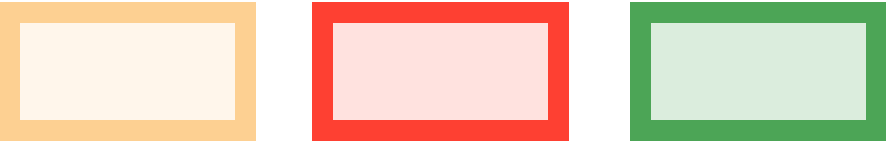}} )
		denote Specialized Evidence, General Evidence, and the Synergy Anchor, respectively. 
		a) Overall framework. Frozen foundation encoders extract features split into Specialized and General Evidence. A task-trained branch provides a Synergy Anchor, and a logit router adaptively aggregates predictions from all three sources.
		b) Training constraints. $\mathcal{L}_{\mathrm{orth}}$ reduces evidence redundancy, $\mathcal{L}_{\mathrm{align}}$ encourages cross-modal consistency, and $\mathcal{L}_{\mathrm{ground}}$ aligns foundation features with the Synergy Anchor.}
	\label{fig:method}
\end{figure*}

\textsc{Focus} organizes multimodal diagnosis into three stages, as illustrated in Fig.~\ref{fig:method}: general--specialized evidence decomposition, semantic grounding with a synergy anchor, and tripartite diagnostic logit routing.
\textbf{First}, we decouple the features from ophthalmic foundation models into specialized and general evidence.
To preserve this distinction in the feature space, we introduce disentanglement regularization that promotes cross-modal consistency in the general evidence while reducing redundancy between the general and specialized evidence.
\textbf{Second}, we use a semantic anchor learned by a lightweight multimodal branch on the target task to ground the foundation-derived evidence, aligning it with task-specific diagnostic semantics.
\textbf{Third}, a tripartite logit routing mechanism adaptively orchestrates the predictions from general evidence, specialized evidence, and synergy anchor, emphasizing the most reliable diagnostic cues for each patient under varying modality composition.

\subsection{General--Specialized Evidence Decomposition}\label{sec:disentangled_evidence}
\textsc{Focus} leverages unimodal priors from foundation models by decomposing them into specialized and general components. 
Specifically, \textit{General Evidence} is designed to model diagnostic cues that are consistently reflected across multiple modalities, thereby establishing a stable diagnostic baseline.
Concurrently, \textit{Specialized Evidence} captures diagnostic cues that are unique to, or more reliably observed in, a particular modality, extending the shared diagnostic baseline with modality-specific findings.
This design is inspired by clinical diagnostic paradigms in ophthalmology. For instance, CFP, OCT, and RNFLT provide observations that jointly support the assessment of glaucomatous structural damage, while their modality-specific observations, such as optic disc cupping in CFP or retinal structural alterations in OCT, constitute complementary Specialized Evidence.
\paragraph{Specialized Evidence.} For patient $n$, \textsc{Focus} employs the corresponding unimodal foundation model for each available modality $k\in\mathcal{M}_n$ to extract a feature $\bm{e}_{\text{FM},n}^{k}$, which serves as a strong prior for diagnosis. To seamlessly integrate heterogeneous foundation representations, we introduce a feature adapter, $\operatorname{Adapter}^{k}(\cdot)$,  that maps $\bm{e}_{\text{FM},n}^{k}$ into a unified dimension. Each feature is processed as follows:
\begin{equation}
	\small
	\bm{s}^k_n=\phi^{k}_{s}(\operatorname{Adapter}^{k}(\bm{e}_{\text{FM},n}^{k})),
	\vspace{-2pt}
	\label{eq:private_evidence}
\end{equation}
where $\phi^{k}_{s}(\cdot)$ represents an evidence mapper tailored to the $k$-th modality to provide \textit{Specialized Evidence}, \ie, $\{\bm{s}^k_n\}_{k\in\mathcal{M}_n}$.

\paragraph{General Evidence.}
In parallel, \textsc{Focus} adopts a shared evidence mapper to extract general diagnostic priors from heterogeneous foundation representations, as follows:
\begin{equation}
	\bm{g}^k_n=\phi_{g}(\operatorname{Adapter}^{k}(\bm{e}_{\text{FM},n}^{k})),
	\vspace{-2pt}
	\label{eq:general_evidence}
\end{equation}
where $\phi_{g}(\cdot)$ is shared across all modalities.
To aggregate these diverse cues into a unified cross-modal representation, a $\mathrm{CLS}$ token $\bm{g}_{\mathrm{cls}}$ is employed to contextualize the valid tokens across all modalities through self-attention:
\begin{equation}
	\small
	\bm{g}_n =
	\mathrm{SelfAttn}([\bm{g}_{\mathrm{cls}}, \{\bm{g}^k_n\}_{k\in\mathcal{M}_n}])_{\mathrm{cls}}.
	\vspace{-2pt}
	\label{eq:global_general_evidence}
\end{equation}
The derived global representation $\bm{g}_n$ serves as a modality-invariant diagnostic summary across all available modalities, which we refer to as the diagnostic \textit{General Evidence}.

\paragraph{Disentanglement Regularization.}
To encourage the General Evidence and Specialized Evidence to capture complementary diagnostic insights, we introduce a dual-constraint disentanglement regularization.
To reduce redundancy between General Evidence and Specialized Evidence, we first minimize a soft orthogonality loss:
\begin{equation}
	\small
	\mathcal{L}_{\mathrm{orth}} =
	\mathbb{E}_{n} [ \mathbb{E}_{k \in \mathcal{M}_n} [ | \cos(\bm{g}_n^k, \bm{s}_n^k) | ] ],
	\vspace{-2pt}
	\label{eq:orth_loss}
\end{equation}
where $\mathcal{M}_n$ denotes the set of available modalities for the $n$-th patient.
Moreover, before aggregating them into the global General Evidence $\bm{g}_n$, we encourage the per-modality general tokens $\{\bm{g}_n^k\}_{k\in\mathcal{M}_n}$ to encode modality-invariant disease semantics. 
We match the mini-batch distributions of General Evidence from different modalities using Central Moment Discrepancy (CMD)~\cite{zellinger2017central}, which explicitly 
reduces differences between their order-wise central moments without requiring kernel or adversarial discriminator estimation.
For two sets of bounded representations $X$ and $Y$, the $T$-order empirical CMD is defined as:
\begin{equation}
	\small
	\begin{aligned}
		\mathrm{CMD}_{T}(X,Y)
		&=
		\frac{1}{|b-a|}
		\left\|\mathbb{E}(X)-\mathbb{E}(Y)\right\|_2 \\
		&\quad
		+ \sum_{t=2}^{T}
		\frac{1}{|b-a|^t}
		\left\|\bm{c}_{t}(X)-\bm{c}_{t}(Y)\right\|_2 ,
	\end{aligned}
	\vspace{-2pt}
	\label{eq:cmd}
\end{equation}
where $\mathbb{E}(X)$ denotes the empirical mean of $X$, and 
$\bm{c}_{t}(X)=\mathbb{E}[(X-\mathbb{E}(X))^t]$ denotes the $t$-th order central moment computed coordinate-wise.
Given a mini-batch $\mathcal{B}$, let 
$\mathcal{B}_{uv}\!\!=\!\!\{n\in\mathcal{B}\!\!\mid\!\!u,v\!\!\in\!\!\mathcal{M}_n\}$ denote the patients where modalities $u$ and $v$ are both available. We define the CMD-based align loss as:
\begin{equation}
	\small
	\mathcal{L}_{\mathrm{align}}
	=
	\mathbb{E}_{(u, v)\in\Omega_{\mathcal{B}}}
	\left[
	\mathrm{CMD}_{T}
	\left(
	\bm{g}_{\mathcal{B}_{uv}}^u,\,
	\bm{g}_{\mathcal{B}_{uv}}^v
	\right)
	\right],
	\vspace{-2pt}
	\label{eq:align_loss}
\end{equation}
where $\Omega_{\mathcal{B}}\!\!=\!\!\{(u, v)\!\!\mid\!\!u\!\!<\!\!v,\ |\mathcal{B}_{uv}|\!\!\ge\!\!2\}$ is the set of valid modality pairs in the mini-batch.
Together, these complementary objectives effectively decouple the latent spaces: while the alignment loss unifies modality-invariant semantics, the orthogonality loss encourages Specialized Evidence to capture unique and complementary diagnostic insights.

\subsection{Semantic Grounding with a Synergy Anchor}
\label{sec:anchor_grounding}
Although inheriting the powerful representation capabilities of foundation models, the constructed evidence suffers from the heterogeneity and biases of these independently developed unimodal encoders. 
To provide a Synergy Anchor for coordinating heterogeneous foundation-derived evidence, a lightweight multimodal model $E_a$ is trained from scratch using the diagnostic supervision. 
Since $E_a$ is optimized directly on the target diagnosis task, its latent representation encodes compact multimodal semantics. We therefore use its output as the Synergy Anchor:
\begin{equation}
	\small
	\bm{a}_{n} = E_{a}(\{x_n^k\}_{k\in\mathcal{M}_n},\bm{m}_n).
	\vspace{-2pt}
\end{equation}
To ground the foundation-derived evidence with this anchor, we aggregate the \textit{General Evidence} $\bm{g}_n$ and the \textit{Specialized Evidence} $\{\bm{s}_n^k\}_{k\in\mathcal{M}_n}$ into a multimodal fused representation:
\begin{equation}
	\small
	\bm{e}_{\mathrm{fused},n} = F(\bm{g}_n,\{\bm{s}_n^k\}_{k\in\mathcal{M}_n}),
	\vspace{-2pt}
\end{equation}
where $F(\cdot)$ is a fusion-and-projection module that maps the constructed evidence into the anchor space.
Let $\bar{\bm{e}}_n$ and $\bar{\bm{a}}_{n}$ denote the L2-normalized fused evidence and Synergy Anchor, respectively.
We then employ InfoNCE~\cite{oord2018representation} to align each fused foundation-derived representation with its corresponding Synergy Anchor in a shared
diagnostic space, while treating anchors from other samples in the mini-batch as negatives:
\begin{equation}
	\small
	\mathcal{L}_{\mathrm{ground}}
	=
	\mathbb{E}_{n}[
	-\log
	\frac{\exp\left(\bar{\bm{e}}_n^\top \bar{\bm{a}}_n / \tau\right)}
	{\sum_{j\in\mathcal{B}}\exp\left(\bar{\bm{e}}_n^\top \bar{\bm{a}}_j / \tau\right)}
	],
	\vspace{-2pt}
	\label{eq:ground_loss}
\end{equation}
where $\mathcal{B}$ denotes the mini-batch and $\tau$ is the temperature parameter.
Through this anchor-guided semantic alignment, the foundation-derived evidence is encouraged to preserve its rich pretrained representations while being calibrated toward coherent multimodal diagnostic semantics.

\subsection{Tripartite Diagnostic Logit Routing}
\label{sec:evidence_aggregation}
The final prediction is generated by a tripartite logit-level router. 
Instead of collapsing all disparate clues into a single, monolithic representation, \textsc{Focus} explicitly maintains three distinct diagnostic logits from \textit{General Evidence} $\bm{g}_n$, \textit{Specialized Evidence} $\{\bm{s}^k_n\}_{k=1}^K$, and Synergy Anchor $\bm{a}_{n}$:
\begin{equation}
	\small
	\bm{\ell}_{\text{g},n} = h_{\text{g}}(\bm{g}_n),~~~
	\bm{\ell}_{\text{s},n}^k = h_{\text{s}}^k(\bm{s}^k_n),~~~
	\bm{\ell}_{\text{a},n} = h_{\text{a}}(\bm{a}_{n}),
	\vspace{-2pt}
\end{equation}
where $h_{\text{g}}(\cdot)$, $h_{\text{s}}^k(\cdot)$, and $h_{\text{a}}(\cdot)$ denote separate classification heads for each source, ultimately producing $K+2$ logits.
The router $R$ adaptively aggregates these diverse predictions by concatenating the aforementioned branch features and projecting them into routing scores $\bm{r}\in \mathbb{R}^{C\times(K+2)}$:
\begin{equation}
	\small
	\bm{r}_n = R([\bm{g}_{n};\bm{a}_{n};\bm{s}^1_n;\cdots;\bm{s}^K_n]).
	\vspace{-2pt}
\end{equation} 
The routing weight $\alpha_{n,j}$ for the $j$-th branch of sample $n$ is computed via a temperature-scaled softmax operation: 
\begin{equation}
	\small
	\alpha_{n,j} = \frac{m_{n,j} \exp(\bm{r}_{n,j} / \tau)}{\sum_{q=1}^{K+2} m_{n,q} \exp(\bm{r}_{n,q} / \tau)},
	\vspace{-2pt}
\end{equation}
where $\tau$ is the temperature parameter and $m_{n,j}\!\in\!\{0,1\}$ is a binary availability mask to handle unavailable logits.
We denote the corresponding weights for the general, specialized, and synergy branches as $\alpha_{\text{g},n}$, $\{\alpha_{\text{s},n}^k\}_{k=1}^{K}$, and $\alpha_{\text{a},n}$, respectively.
$R$ outputs a separate set of routing scores for each disease category, and the routing weights are computed and applied class-wise.
The final diagnostic predictions are obtained via a weighted sum of these logits:
\begin{equation}
	\small
	\bm{\ell}_{\mathrm{final},n}
	=
	\alpha_{\text{g},n}\bm{\ell}_{\text{g},n}
	+
	\sum\nolimits_{k=1}^{K}\alpha_{\text{s},n}^k\bm{\ell}_{\text{s},n}^k
	+
	\alpha_{\text{a},n}\bm{\ell}_{\text{a},n}.
	\vspace{-2pt}
	\label{eq:final_logits}
\end{equation}
By operating directly at the logit level, \textsc{Focus} safeguards the independent diagnostic judgment from each representation while adaptively adjusting their contributions for each sample across different modality compositions.

\subsection{Training Objective}
\label{sec:training_objective}
\textsc{Focus} is optimized using diagnostic supervision together with auxiliary regularization terms that shape the learned evidence spaces.
The overall objective is formulated as:
\begin{equation}
	\small
	\mathcal{L}
	=
	\mathcal{L}_{\mathrm{task}}
	+
	\lambda_{\mathrm{1}}\mathcal{L}_{\mathrm{ground}}
	+
	\lambda_{\mathrm{2}}\mathcal{L}_{\mathrm{orth}}
	+
	\lambda_{\mathrm{3}}\mathcal{L}_{\mathrm{align}},
	\vspace{-2pt}
	\label{eq:total_loss}
\end{equation}
where $\mathcal{L}_{\mathrm{task}}$ denotes the cross-entropy loss for the diagnostic task and $\lambda_{1}$, $\lambda_{2}$, and $\lambda_{3}$ are weighting hyperparameters that balance the auxiliary objectives.

\section{Experiments}
\begin{table*}[!t]
	\centering
	\setlength{\tabcolsep}{4pt}
	\hspace{-2em}
	\resizebox{\textwidth}{!}{
		\setlength\tabcolsep{8pt}
		\renewcommand\arraystretch{1}
		\begin{tabular}{c||*{6}{M{0.90cm}}|*{6}{M{0.90cm}}}
			\hline\thickhline
			& \multicolumn{6}{c|}{Validation} & \multicolumn{6}{c}{Test}  \\ 
			\multirow{-2}{*}{Method}
			& mAP & AUPRC & AUROC & mF1 & mP & mR
			& mAP & AUPRC & AUROC & mF1 & mP & mR \\
			\hline
			\hline
			SML
			& \underline{81.03} & \underline{80.84} & \underline{90.81} & \underline{77.34} & 79.01 & \underline{75.90} 
			& 80.13 & 80.13 & \underline{89.59} & \underline{73.65} & 75.76 & \underline{71.91}\\
			EF 
			& 80.37 & 80.25 & 89.60 & 74.61 & 79.32 & 71.55 
			& \underline{80.19} & \underline{80.16} & 89.51 & 72.28 & 77.58 & 69.38\\
			LF 
			& 79.92 & 79.87 & 89.62 & 72.55 & 78.24 & 68.27 
			& 79.49 & 79.49 & 89.24 & 72.42 & 78.11 & 68.20\\
			GMU
			& 78.27 & 78.19 & 88.42 & 71.21 & 76.51 & 67.23  
			& 78.58 & 78.56 & 88.27 & 69.91 & 77.28 & 65.57 \\
			TFN
			& 77.57 & 77.50 & 88.40 & 71.40 & 75.89 & 67.70  
			& 78.61 & 78.56 & 87.99 & 72.35 & \textbf{78.47} & 67.99 \\
			LMF 
			& 79.75 & 79.70 & 89.13 & 74.07 & \textbf{79.76} & 69.65 
			& 79.74 & 79.72 & 89.11 & 72.66 & \underline{78.33} & 68.43\\
			MulT
			& 79.74 & 79.71 & 89.78 & 73.41 & 75.76 & 71.22 
			& 79.27 & 79.30 & 89.37 & 72.80 & 76.90 & 69.46\\
			SKMoE
			& 77.48 & 77.39 & 88.12 & 72.46 & 75.44 & 69.80  
			& 79.70 & 79.68 & 89.06 & 72.10 & 76.21 & 68.72 \\
			DSMoE
			& 78.24 & 78.17 & 88.45 & 71.78 & 76.22 & 67.96  
			& 79.83 & 79.82 & 89.15 & 73.02 & 77.74 & 69.29 \\
			\hline
			\textbf{Ours} 
			& \textbf{83.97} & \textbf{83.87} & \textbf{91.95} & \textbf{78.33} & \underline{79.55} & \textbf{77.29} 
			& \textbf{82.88} & \textbf{82.82} & \textbf{91.31} & \textbf{75.82} & 78.12 & \textbf{73.80}\\
			\hline
		\end{tabular}
	}
	\caption{
		Main results for multi-label ophthalmic diagnosis on the validation and test sets of the in-house clinical cohort.
		Metrics are macro-averaged across labels.
		Best and second-best values are bolded and underlined, respectively.
	}
	\label{tab:private_main}
\end{table*}

\begin{table*}[h]
	\centering
	\setlength{\tabcolsep}{4pt}
	\hspace{-2em}
	\resizebox{\textwidth}{!}{
		\setlength\tabcolsep{8pt}
		\renewcommand\arraystretch{1}
		\begin{tabular}{c||*{6}{M{0.90cm}}|*{6}{M{0.90cm}}}
			\hline\thickhline
			\multirow{2}{*}{Method}
			& \multicolumn{6}{c|}{\textit{Glaucoma Diagnosis}}
			& \multicolumn{6}{c}{\textit{Retinal Disease Diagnosis}} \\
			& Acc & AUPRC & AUROC & mF1 & Sens & Spec
			& mAP & AUPRC & AUROC & mF1 & mP & mR \\
			\hline
			\hline
			SML
			& 75.25 & 85.32 & 82.80 & 74.81 & 61.96 & \textbf{88.58}
			& 68.07 & 67.38 & \underline{87.66} & 47.66 & 63.46 & 42.36 \\
			
			EF
			& 76.03 & \underline{85.69} & \underline{84.19} & 75.89 & 68.24 & 83.86
			& 67.49 & 66.83 & 86.20 & 54.97 & 62.50 & 49.70 \\
			LF
			& 74.56 & 84.35 & 83.14 & 74.43 & 67.25 & 81.89
			& 65.92 & 64.31 & 86.39 & 54.29 & 61.57 & 49.53 \\
			GMU
			& 75.34 & 85.08 & 83.62 & 75.33 & \textbf{72.75} & 77.95  
			& 63.20 & 62.74 & 85.28 & 53.52 & 58.60 & 50.91 \\
			TFN
			& 75.25 & 84.87 & 83.28 & 75.03 & 65.88 & 84.65  
			& 64.82 & 64.49 & 84.51 & 56.00 & \textbf{64.37} & 53.02 \\
			LMF
			& 75.44 & 85.08 & 83.61 & 75.30 & 67.84 & 83.07
			& 65.43 & 63.86 & 86.31 & 55.60 & 57.97 & 55.10 \\
			MulT
			& 75.83 & 85.14 & 83.76 & 75.53 & 64.51 & \underline{87.20}
			& \underline{69.56} & \underline{68.58} & 86.84 & \underline{58.12} & 61.69 & \underline{56.99} \\
			SKMoE
			& \underline{76.42} & 84.21 & 83.17 & \underline{76.34} & 70.39 & 82.48  
			& 61.97 & 61.57 & 84.58 & 55.33 & 58.12 & 54.87 \\
			DSMoE
			& 74.66 & 84.37 & 83.37 & 74.45 & 65.49 & 83.86  
			& 63.60 & 63.22 & 84.48 & 53.79 & 61.22 & 51.70 \\
			
			\hline
			\textbf{Ours}
			& \textbf{77.80} & \textbf{87.09} & \textbf{85.15} & \textbf{77.70} & \underline{70.98} & 84.65
			& \textbf{70.06} & \textbf{68.81} & \textbf{90.71} & \textbf{61.53} & \underline{64.10} & \textbf{60.39} \\
			\hline
		\end{tabular}
	}
	\caption{
		Main results for glaucoma and retinal disease diagnosis on the test sets of public multimodal benchmarks.
		Metrics for retinal disease diagnosis are macro-averaged across labels.
		Best and second-best values are bolded and underlined, respectively.
	}
	\label{tab:public_main}
\end{table*}

\subsection{Experimental Setup}
\paragraph{Data Collection and Datasets.}
The proposed model is evaluated on an in-house clinical cohort and public ophthalmic benchmarks.
$\triangleright$~\underline{In-house Benchmark.}
We construct an in-house multimodal ophthalmic cohort for multi-label diagnosis, comprising 6,114 visit-level records from 3,558 patients with UWF, OCT, and clinical notes, covering five ophthalmic diseases.
$\triangleright$~\underline{Public Benchmarks.}
To evaluate performance across datasets, modalities, and clinical settings, we further test on two public benchmark suites. 
The binary glaucoma diagnosis suite is built from GAMMA~\cite{wu2023gamma}, PAPILA~\cite{kovalyk2022papila}, Harvard-GF~\cite{luo2024harvardgf}, and GLEAM~\cite{wang2026gleam}, covering CFP, SLO, OCT, and RNFLT maps.
The multi-label retinal disease diagnosis suite is built from OCT-AND-EYE-FUNDUS~\cite{cano2022dataset}, MPOS~\cite{wang2024non}, and TOPCON-MM~\cite{wang2023fundus}, covering CFP, OCT, and FFA for 10 retinal pathologies.
All datasets use a 7:1:2 \textsc{train/val/test} split, at the patient level wherever patient identifiers are available; public benchmarks are further stratified by source.

\paragraph{Metrics.}
Several established metrics are adopted: AUROC, AUPRC, macro F1-score (mF1), accuracy (Acc), sensitivity (Sens), specificity (Spec), mean average precision (mAP), macro precision (mP), and macro recall (mR). 
Higher values indicate better performance. 

\paragraph{Baselines.}
To evaluate \textsc{Focus} under limited paired supervision, we compare it with Supervised Multimodal Learning (SML)~\cite{wang2020makes} and representative foundation-representation fusion baselines across three categories: 
(1) basic strategies, namely early (EF) and late fusion (LF)~\cite{baltruvsaitis2018multimodal}; (2) interaction-based methods such as Gated Multimodal Units (GMU)~\cite{arevalo2017gated}, Tensor Fusion Network (TFN)~\cite{Tensorf}, and Low-rank Multimodal Fusion (LMF)~\cite{liu2018efficient}; and (3) transformer- or expert-based methods, including Multimodal Transformer (MulT)~\cite{tsai2019multimodal}, Sparse Top-$K$ Mixture-of-Experts (SKMoE)~\cite{han2024fusemoe}, and Dense Soft-Gated Mixture-of-Experts (DSMoE)~\cite{cheng2024mixtures}. 
All fusion baselines utilize the same modality-specific foundation representations as \textsc{Focus}. 

\paragraph{Implementation Details.}
All experiments run on two RTX 4090 GPUs and are averaged over three random seeds.
For fairness, all methods share identical data splits, preprocessing, and evaluation protocols.
For the public datasets, \textsc{Focus} was trained for 50 epochs with AdamW, a learning rate of $1\!\times\!10^{-4}$, cosine decay, batch size 256. For the in-house dataset, we used 30 epochs, a learning rate of $2\!\times\!10^{-4}$, and a multi-step scheduler.
Off-the-shelf foundation models are tailored to each modality: RETFound~\cite{zhou2023foundation} for CFP/UWF/OCT, MIRAGE~\cite{morano2025multimodal} for SLO, RNFLT2Vec~\cite{shi2024rnflt2vec} for RNFLT maps, VisionFM~\cite{qiu2024development} for FFA, and BioLinkBERT~\cite{yasunaga2022linkbert} for clinical text.

\begin{figure*}[t]
	\centering
	\includegraphics[width=\linewidth]{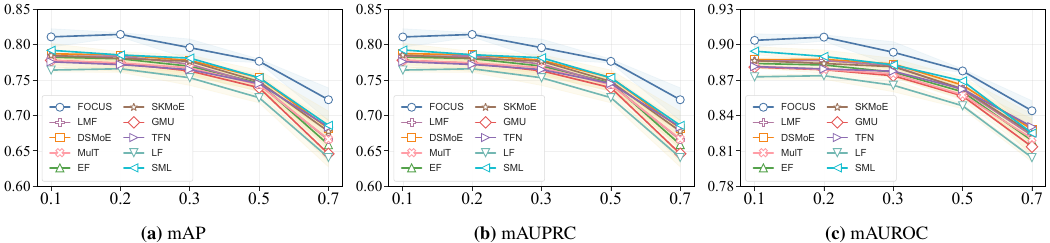}
	\caption{
		Impact of the paired-data missing rate on the in-house cohort.
		We randomly remove training patients with probabilities
		$\{0.1, 0.2, 0.3, 0.5, 0.7\}$ while keeping the validation and test sets unchanged.
		Higher values indicate better performance.
	}
	\label{fig:paired_data_missing_rate}
\end{figure*}

\subsection{Main Results}
\paragraph{In-house Benchmark Results.}
Table~\ref{tab:private_main} shows that \textsc{Focus} consistently delivers the strongest overall diagnostic performance across both validation and test sets.
Its advantage is particularly pronounced in disease ranking and positive-label recognition, raising mAP and AUPRC by 2.94\%/3.03\% on the validation set and 2.69\%/2.66\% on the test set.
Furthermore, it yields notable gains in mF1 (+2.17\%) and mR (+1.89\%) on the test set while maintaining competitive precision, indicating reliable performance on the held-out in-house clinical cohort.

\paragraph{Public Benchmark Results.}
Table~\ref{tab:public_main} evaluates \textsc{Focus} on seven public datasets with heterogeneous modality combinations for glaucoma and retinal disease diagnosis.
In both binary and multi-label tasks, \textsc{Focus} delivers the strongest overall performance, demonstrating highly effective organization of multimodal evidence.
For glaucoma diagnosis, \textsc{Focus} improves Acc, AUPRC, AUROC, and mF1 over the second-best results by 1.38, 1.40, 0.96, and 1.36\%, respectively.
The isolated Sens and Spec maxima correspond to different operating points: compared with the most sensitive baseline, \textsc{Focus} gains 6.70\% in Spec and 2.37\% in mF1, while improving Sens and mF1 over the most specific baseline by 9.02\% and 2.89\%.
For retinal disease diagnosis, its advantage is most pronounced in multi-label discrimination and positive-label coverage, improving AUROC, mF1, and mR by 3.05\%, 3.41\%, and 3.40\%.
\textsc{Focus} further maintains mP within 0.27\% of the best baseline while exceeding it by 7.37\% in mR and 5.53\% in mF1.
Together, these results show that \textsc{Focus} turns heterogeneous foundation representations into coherent diagnostic evidence that performs consistently across diverse datasets and modality settings.

\subsection{Ablation Study}
\begin{table}[t]
	\centering
	\setlength{\tabcolsep}{5pt}
	\renewcommand{\arraystretch}{1}
	\resizebox{\linewidth}{!}{%
		\begin{tabular}{c|*{6}{M{0.90cm}}}
			\hline\thickhline
			Variant & mAP & AUPRC & AUROC & mF1 & mP & mR \\
			\hline
			\hline
			\multicolumn{7}{c}{\textit{Importance of Core Components}} \\
			\hline
			Synergy only & 80.13 & 80.13 & 89.59 & 73.65 & 75.76 & 71.91\\
			FM only & 80.43  & 80.36 & 90.41 & 73.43 & 76.71 & 70.94 \\
			\emph{w/o} General Evidence & 81.00 & 80.96 & 90.12 & 73.64 & 77.62 &  70.29\\
			\emph{w/o} Specialized Evidence & 81.22 & 81.16 & 90.15 & 73.95 & 77.08 & 71.47 \\
			\emph{w/o} Decomposition & 80.68 & 80.60 & 90.05 & 74.05 & 77.20 & 71.54 \\
			\emph{w/o} Logit Router & 80.29 & 80.15 & 89.99 & 74.98 & 77.34 & 72.87 \\
			\hline
			
			\multicolumn{7}{c}{\textit{Analysis of Loss Regularization}} \\
			\hline
			\emph{w/o} $\mathcal{L}_{\mathrm{ground}}$ & 80.44  & 80.38 & 90.21 & 73.22 & 76.79 & 70.46 \\
			\emph{w/o} $\mathcal{L}_{\mathrm{orth}}$ & 81.52 & 81.45 & 90.85 & 73.53 & \textbf{78.29} & 69.87 \\
			\emph{w/o} $\mathcal{L}_{\mathrm{align}}$ & 81.07 & 80.96 & 90.39 & 74.51 & 77.98 & 71.63 \\
			\emph{w/o} $\mathcal{L}_{\mathrm{orth}}+\mathcal{L}_{\mathrm{align}}$ & 80.39 & 80.34 & 89.29 & 73.17 & 77.21 & 69.99 \\
			\hline
			
			\textbf{\textsc{Focus} (Full)} & \textbf{82.88} & \textbf{82.82} & \textbf{91.31} & \textbf{75.82} & 78.12 & \textbf{73.80}\\
			\hline
		\end{tabular}
	}
	\caption{Ablation results on the in-house cohort. The upper and lower blocks assess the contributions of core components and auxiliary regularization terms, respectively.}
	\label{tab:ablation}
\end{table}

\paragraph{Core Components.}
Table~\ref{tab:ablation} examines four structural designs in \textsc{Focus}.
\textbf{(1)} \textit{Synergy only / FM only} keeps only the Synergy Anchor branch or only the disentangled FM evidence branch. Both variants perform worse than the full model, indicating that the two branches provide complementary diagnostic information and are more effective when integrated.
\textbf{(2)} \textit{w/o General/Specialized Evidence} disables the construction of the corresponding evidence module. Removing either one degrades performance, because the decomposition becomes incomplete once shared cross-modal evidence or modality-specific evidence is absent.
\textbf{(3)} \textit{w/o Decomposition} replaces the explicit construction of General and Specialized Evidence with vanilla feature fusion. Its performance remains below that of the full model, suggesting that the gain comes not only from the availability of evidence but also from explicitly organizing it into General and Specialized Evidence.
\textbf{(4)} \textit{w/o Logit Router} replaces the tripartite logit router with simple concatenation. The resulting drop shows the benefit of adaptively balancing the diagnostic logits.
Overall, these results show that every component is necessary for the final performance.

\paragraph{Loss Regularization Terms.}
Regularization is essential for learning distinct and complementary evidence representations. To quantitatively assess the contribution of each proposed constraint, we conduct ablation experiments by removing the corresponding loss terms individually and jointly.
Omitting $\mathcal{L}_{\mathrm{ground}}$ leads to a performance drop, suggesting that evidence extracted from foundation models still requires task-specific semantic grounding provided by the Synergy Anchor. 
Ablating $\mathcal{L}_{\mathrm{orth}}$ weakens the separation between General and Specialized Evidence, whereas removing $\mathcal{L}_{\mathrm{align}}$ impairs the cross-modal consistency of General Evidence.
When both regularization losses $\mathcal{L}_{\mathrm{orth}}+\mathcal{L}_{\mathrm{align}}$ are removed, the more pronounced degradation further indicates that reducing redundancy and maintaining cross-modal consistency provide complementary constraints for organizing heterogeneous foundation representations.

\begin{table}[t]
	\centering
	\small
	\setlength{\tabcolsep}{4pt}
	\renewcommand{\arraystretch}{1}
	\resizebox{\columnwidth}{!}{
		\begin{tabular}{*{3}{M{0.3cm}}|*{6}{M{0.90cm}}}
			\hline\thickhline
			\multicolumn{3}{c|}{\textbf{Modalities}}
			& \multicolumn{6}{c}{\textbf{Metric: mAP}} \\
			\hline
			U & O & T
			& EF & TFN & LMF & SKMoE & DSMoE & \textbf{\textsc{Focus}} \\
			\hline
			\hline
			\checkmark & \checkmark & \checkmark
			& 78.09 & 77.88 & 77.75 & 78.42 & \underline{78.73} & \textbf{81.09} \\
			\checkmark & \checkmark &
			& 67.20 & 66.73 & 66.82 & 68.01 & \underline{68.33} & \textbf{73.97} \\
			\checkmark & & \checkmark
			& 71.57 & 72.34 & 70.86 & 71.98 & \underline{72.47} & \textbf{74.12} \\
			& \checkmark & \checkmark
			& 75.34 & 74.79 & 74.55 & 75.82 & \underline{75.92} & \textbf{76.07} \\
			\hline
			\checkmark & &
			& 50.19 & 49.78 & 49.35 & 51.03 & \underline{51.13} & \textbf{60.35} \\
			& \checkmark &
			& 62.36 & 61.69 & 61.39 & 62.59 & \underline{63.22} & \textbf{63.48} \\
			& & \checkmark
			& \textbf{65.30} & 64.05 & 63.43 & \underline{64.85} & 61.39 & 64.59 \\
			\hline
			\multicolumn{3}{c|}{Avg.}
			& 67.15 & 66.75 & 66.31 & \underline{67.53} & 67.31 & \textbf{70.53} \\
			\multicolumn{3}{c|}{Worst}
			& 50.19 & 49.78 & 49.35 & 51.03 & \underline{51.13} & \textbf{60.35} \\
			\hline
		\end{tabular}
	}
	\caption{
		mAP on the in-house test cohort across seven modality sets.
		Avg. and Worst denote the mean and minimum.
	}
	\label{tab:modality_composition_mAP}
\end{table}

\subsection{Further Analysis}

\paragraph{Analysis on Different Data Missing Rates.}
Next, we analyze the impact of the paired-data missing rate. Specifically, we randomly remove paired training patients with probabilities
$\{0.1, 0.2, 0.3, 0.5, 0.7\}$, while keeping the patient-level validation and test sets unchanged. All retained patients have complete UWF, OCT, and clinical text inputs. 
We compare \textsc{Focus} with multimodal fusion baselines on the in-house cohort under the same data setup.
The results are shown in Figure~\ref{fig:paired_data_missing_rate}.
\textsc{Focus} consistently outperforms the competing methods across all missing rates in terms of mAP, mAUPRC, and mAUROC. 
Moreover, its performance advantage becomes more pronounced as the missing rate increases.
These results demonstrate the robustness of \textsc{Focus} under limited paired multimodal supervision, owing to its effective use of complementary unimodal priors and multimodal evidence.

\paragraph{Analysis on Modality Composition.}
Following~\cite{woo2023towards}, we randomly drop input modalities during training, enabling a single model to handle arbitrary modality subsets. At test time, the same model is evaluated under each modality combination without combination-specific retraining.
Table~\ref{tab:modality_composition_mAP} compares \textsc{Focus} with representative multimodal baselines across different modality combinations. We make the following observations:
\textbf{(1)} Overall, \textsc{Focus} consistently excels across diverse and varying modality settings.
\textbf{(2)} While conventional baselines rely heavily on text over UWF, \textsc{Focus} nearly matches EF on text ($-0.71\%$) and substantially outperforms DSMoE on UWF ($+9.22\%$), delivering more balanced performance.
\textbf{(3)} This imbalance reflects a broader challenge in multimodal ophthalmic learning, where paired supervision is limited and direct fusion can cause dominant modalities to suppress weaker yet complementary cues. Existing methods often fail to account for how the contribution of each modality changes across different input combinations.
\textbf{(4)} Overall, the performance gains achieved by~\textsc{Focus} stem from its ability to transform fragmented unimodal foundation priors into multimodal diagnostic evidence, while preserving both generalizable and modality-specific knowledge and adaptively coordinating their contributions across diverse modality compositions.

\section{Conclusion}
In this paper, we introduce \textsc{Focus}, a framework for ophthalmic cross-modal unification under limited paired supervision. 
\textsc{Focus} decomposes heterogeneous unimodal foundation representations into General and Specialized Evidence, grounds them with a task-specific Synergy Anchor, and adaptively integrates the three evidence sources through masked logit routing.
Extensive experiments on an in-house cohort and two public ophthalmic benchmark suites show that \textsc{Focus} consistently outperforms supervised multimodal and foundation-based fusion baselines.
Ablations and analyses confirm component effectiveness and robustness under reduced supervision and diverse modality compositions.
More broadly, \textsc{Focus} demonstrates the potential of transforming unimodal foundation models from isolated specialists into a flexible multimodal system, offering a promising and practical solution for ophthalmic multimodal learning under limited supervision and dynamic modality composition.

\section*{Ethical Statement}
This study was approved by the Human Research Ethics Committee of the Second Affiliated Hospital, Zhejiang University School of Medicine, under Approval No.~(2026)-0679, and the requirement for informed consent was waived. All in-house clinical data were de-identified before analysis.

{\small
	\bibliography{aaai2027}
}

\end{document}